\documentclass[10pt,a4paper,twocolumn]{article}
\usepackage[margin=19mm,top=18mm,bottom=19mm]{geometry}
\usepackage[T1]{fontenc}
\usepackage{lmodern,microtype,xcolor}
\usepackage{amsmath,amssymb,mathtools}
\usepackage{booktabs}
\usepackage{graphicx}
\usepackage{needspace}
\usepackage{placeins}
\usepackage[round,authoryear]{natbib}
\usepackage[colorlinks=true,linkcolor=black,citecolor=black,urlcolor=blue!55!black]{hyperref}
\usepackage{enumitem}
\usepackage{titlesec}
\setlist[itemize]{leftmargin=1.6em,topsep=2pt,itemsep=1pt}
\titleformat{\section}{\normalsize\bfseries}{\thesection}{0.7em}{}
\titleformat{\subsection}{\normalsize\bfseries}{\thesubsection}{0.7em}{}
\titlespacing*{\section}{0pt}{10pt}{5pt}
\titlespacing*{\subsection}{0pt}{8pt}{4pt}
\newcommand{\R}{\mathbb{R}}
\newcommand{\data}{\mathcal D}
\newcommand{\Y}{\mathcal Y}

\title{\vspace{-2em}\textbf{When Do Quadratic Last Layers Help?}\\[2pt]\normalsize A Study of Fixed Representations and Classifier Expressivity}
\author{
Diemid Rybchenko\textsuperscript{1}\thanks{Undergraduate Student},
Mateusz Pyla\textsuperscript{1}\thanks{PhD Student} \\[1ex]
\small \textsuperscript{1} Group of Machine Learning Research, Jagiellonian University in Cracow \\
\small \texttt{{diemid.rybchenko@student.uj.edu.pl, mateusz.pyla@doctoral.uj.edu.pl}}
}
\date{}
\begin{document}
\maketitle
\vspace{-2.0em}
\begin{center}\bfseries Abstract\end{center}
\begingroup\small\itshape\noindent
A linear classifier is a common choice for a frozen neural representation. A quadratic head can model interactions between features, but its added capacity may not improve accuracy. We compare linear VBLL, quadratic MAP, and quadratic VBLL using two encoders: one trained on the first two classes and one trained jointly on all classes. On Fashion-MNIST, the quadratic head improves validation accuracy over the linear head by 1.59 percentage points with the first-task encoder, but only 0.03 points with the jointly trained encoder. Some pixel-based classifiers and GDumb obtain higher absolute accuracy than the first-task-encoder pipeline under different training and evaluation protocols. In a separate full-rehearsal class-incremental experiment, updating old quadratic parameters gives small gains over freezing them, while joint quadratic fitting remains stronger. Quadratic MAP and VBLL have nearly identical accuracy in the reported joint experiments, so we do not observe a measurable accuracy advantage of quadratic VBLL over quadratic MAP. These results suggest that the usefulness of quadratic heads depends on how the features were learned.
\par\endgroup
\vspace{3pt}

\section{Introduction}
A frozen feature extractor is primarily used when we want to train a new classifier without updating a whole network. The usual choice is a linear head. A linear head is simple and often sufficient, but it can be restrictive if the representation was learned from only a small subset of the classes. One possible response is to make the classifier more expressive instead of changing the feature extractor.

We study a specific version of that idea: a class-specific quadratic last layer. The quadratic term models pairwise interactions between feature coordinates. Unlike a class covariance classifier, its coefficients are learned directly to separate classes. The model can also be trained with a variational Bayesian last-layer objective. A key question, however, is whether any improvement comes from the quadratic decision function, the Bayesian formulation, or simply the particular representation on which the head is trained.

Therefore, our main question is: \emph{When does a discriminatively trained quadratic last layer improve over a linear last layer, and how does this change when the encoder is trained on more classes?} We compare heads on identical frozen features within each encoder regime, then compare the two regimes.

Our starting point was a class-incremental experiment in which a LeNet-5 encoder was trained on the first two classes and then frozen. The last layer was updated as more classes appeared. Updating old quadratic parameters gave a small improvement in this setup, but raised two questions: if all earlier training examples remain available, why restrict the classifier to historical posterior parameters? Moreover, why expect a representation learned from two classes to work well for all later classes? To address these questions, we compared jointly trained encoders and simple pixel classifiers with the original setup.

On Fashion-MNIST, a jointly fitted quadratic head improves validation accuracy from 77.47\% to 79.07\% with the first-task encoder. With the jointly trained encoder, accuracy changes only from 88.97\% to 89.01\%. Simpler pixel-based classifiers and GDumb also outperform the original pipeline in their own evaluation protocols. Quadratic MAP and VBLL give almost identical accuracy in these joint experiments. We therefore study the effect of quadratic decision functions separately from claims about Bayesian uncertainty. The sequential experiments serve as an additional test of which head parameters are updated.

\begin{figure}[t]
\centering
\IfFileExists{encoder_ab.pdf}{%
  \includegraphics[width=\linewidth,height=42mm,keepaspectratio]{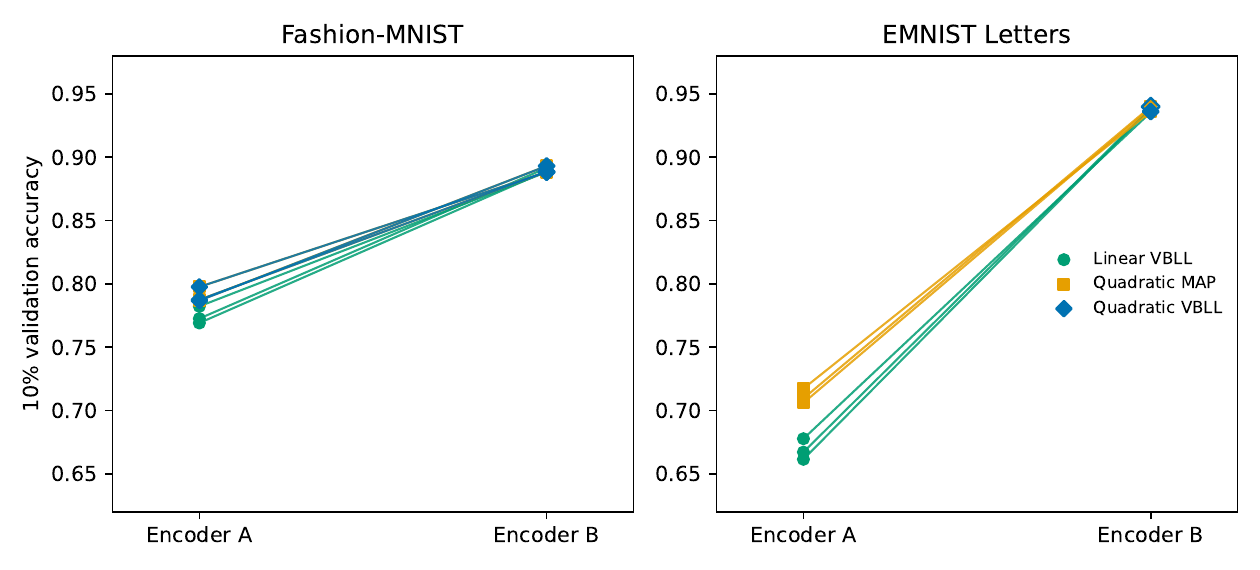}%
}{%
  \fbox{\parbox[c][35mm][c]{\dimexpr\linewidth-2\fboxsep-2\fboxrule\relax}{\centering\footnotesize Figure file missing: \texttt{encoder\_ab.pdf}}}%
}
\caption{Paired 10\% validation accuracy for the same seed on Encoder A and Encoder B.
Each line is one seed. Linear VBLL, Quadratic MAP, and Quadratic VBLL are separate series.
Joint quadratic VBLL was not fitted for EMNIST Encoder A.
EMNIST Encoder B quadratic VBLL runs for seeds 0 and 1 did not meet the prespecified KKT threshold; seed 2 has no saved fit. These points are exploratory, not certified three-seed results.}
\label{fig:encoder-ab}
\end{figure}

\section{Quadratic Last-Layer Model}
\subsection{Fixed representations and scores}
Let $r(x)\in\R^d$ be the frozen feature vector of an input $x$, with $d=128$. The encoder output is standardized using the coordinate-wise mean and standard deviation measured on the training examples of the first task. These statistics are kept fixed. A linear feature map $\psi(r)\in\R^{257}$ concatenates $r/\sqrt{128}$, 128 fixed random Fourier features, and a bias. For each class $c$ we consider the score
\begin{equation}\label{eq:score}
\eta_c(r)=\mu_c^\top\psi(r)+\frac{r^\top B_c r}{d},\qquad B_c=B_c^\top.
\end{equation}
The linear model sets $B_c=0$. The quadratic model learns one symmetric matrix per class. We call the variational version QUAD-VBLL, following the last-layer formulation of \citet{harrison2024vbll}. These matrices are not covariance estimates and do not have to be positive semidefinite.

For optimization, $q(r)=\operatorname{vech}_{\sqrt 2}(rr^\top)/d$ and $b_c=\operatorname{vech}_{\sqrt 2}(B_c)$. The diagonal entries are unchanged and off-diagonal entries are multiplied by $\sqrt 2$. Then $b_c^\top q(r)=r^\top B_c r/d$ and $\|b_c\|_2^2=\|B_c\|_F^2$. The quadratic map has $d(d+1)/2=8256$ coordinates. The feature scales are part of the model: changing them also changes the effective strength of the regularization.

\subsection{Variational and MAP objectives}
For each class the variational linear factor is $q(w_c)=\mathcal N(\mu_c,s_cI_{257})$ with $s_c\in[2^{-14},1]$. The quadratic factor is $q(v_c)=\mathcal N(b_c,I_{8256})$. Both have standard normal priors. In particular, the quadratic covariance is \emph{fixed}; only its mean is trained. With $\eta_c$ from Eq.~\eqref{eq:score}, the optimized per-example Jensen loss, up to a parameter-independent term, is
\begin{equation}\label{eq:loss}
\begin{aligned}
\ell(x,y)={}&\log\sum_{c\in\Y}\exp\Bigl(
\eta_c(r(x))\\[-2pt]
&\quad+\tfrac{s_c}{2}\|\psi(r(x))\|_2^2\Bigr)
-\eta_y(r(x)).
\end{aligned}
\end{equation}
For jointly fitted classes the objective is $\sum_{(x,y)\in\data}\ell(x,y)$ plus the Gaussian KL terms
\begin{equation}\label{eq:kl}
\frac12\sum_{c\in\Y}\!\Bigl[\|\mu_c\|_2^2
+257(s_c-1-\log s_c)\\[-3pt]
+\|B_c\|_F^2\Bigr].
\end{equation}
We do not divide this penalty by the number of examples and do not tune a separate prior coefficient in the original experiments. The term $\frac12\|q(r)\|^2$ omitted from Eq.~\eqref{eq:loss} is shared by all classes because the quadratic covariance is fixed to the identity; its removal does not change the minimizer. Appendix~\ref{app:derivation} gives the short derivation.

A separate quadratic MAP control minimizes the ordinary cross-entropy of the mean scores $\eta_c$, plus $\tfrac12\sum_c(\|\mu_c\|_2^2+\|B_c\|_F^2)$. It does not learn $s_c$ and is a \emph{different objective}. Comparing quadratic MAP with quadratic VBLL therefore tests whether variational training produces a measurable performance difference; it does not isolate a single variance parameter causally.

All reported predictions use $\arg\max_c\eta_c$ or the softmax of $\eta$ for negative log-likelihood (NLL). They are not obtained by integrating the softmax over the variational posterior. The minimized objective is convex in the free head parameters for fixed features; the Gaussian penalties make it strictly convex. No claim is made about joint optimization of the encoder or about generalization from an optimization certificate.

\subsection{Sequential update as an additional experiment}
The original class-incremental protocol adds two classes per task. The encoder is trained on task 0 and frozen; the learner retains all training examples of the classes seen so far. At task $t$, each new class begins with $(\mu_c,s_c,B_c)=(0,1,0)$. We compare two rules using the same data and objective. \emph{Frozen} trains only the parameters of the new classes. \emph{Adaptive} also updates $B_c$ for every old class, but holds its historical $(\mu_c,s_c)$ fixed. Joint fitting, by contrast, releases all class parameters and trains on the entire observed class set.

The Adaptive--Frozen contrast isolates the effect of allowing historical quadratic means to change in \emph{this} setting. It does not explain why holding historical linear parameters fixed would be preferable to joint fitting when old data are available. We therefore treat this result as an ablation, not as the main motivation of the paper.

\section{Experimental Design}
\subsection{Data, encoder regimes, and splits}
We use Fashion-MNIST (10 classes) and EMNIST Letters (26 classes). Each task adds two classes in their fixed label order. In the original Encoder A regime, a LeNet-5 with a 128-dimensional code is trained for five epochs on task 0 using Adam (learning rate $10^{-3}$, batch size 128), then frozen. Encoder A is trained exclusively on the task-0 subset of the stratified \(90\%\)\ training partition. Encoder B is a separate \emph{joint} reference: its representation is trained with access to the training examples of all classes, then frozen before the last-layer comparison. Encoder B is therefore not a feasible encoder at the start of the class-incremental sequence. This comparison changes the encoder-training procedure; it does not isolate a single measure of representation quality.

The official training set is divided once, with stratified split seed 0, into 90\% head-training data and 10\% held-out validation data. Fashion-MNIST provides 54,000 training and 6,000 validation images; its separate official test set contains 10,000 images. EMNIST Letters provides 112,320 training and 12,480 validation images; its official test has 20,800 images. EMNIST images are transposed and labels are shifted from 1--26 to 0--25. The original QUAD priors, feature dimensions, variance bounds, and optimizer configuration were fixed before this split was used for reporting; the reported validation accuracy was not the output of a hyperparameter search. Existing QUAD heads were evaluated once on their separate official test set without retraining or test-based model selection.

The pixel-based classifiers and GDumb use a different split: a stratified 64/16/20 training/validation/test partition of the pooled original train and test images. Baseline hyperparameters are selected on the 16\% validation partition and reported on its 20\% test partition. This is \emph{not} the official dataset test used by QUAD. We report the split for each result and do not treat the two test sets as identical. Encoder B results are reported on the available 10\% QUAD validation split.

\subsection{Comparisons and reporting}
We examine three questions. The first is whether a quadratic readout improves over a linear one \emph{within the same frozen representation}, using joint training on the same features. The second changes how that representation was obtained (Encoder A versus B). The third checks the practical relevance of a more expressive head using simple pixel classifiers and GDumb, which do not use the same frozen features.

Pixel-space controls include nearest-class mean (NCM), PCA followed by LDA or regularized QDA \citep{friedman1989rda}, and logistic regression. Their hyperparameters are selected on validation. GDumb retains a class-balanced image buffer and retrains a LeNet-5 from scratch on that buffer after each task. In our GDumb evaluation this means 50 epochs, Adam $10^{-3}$, cross-entropy, and no augmentation. GDumb can change convolutional features; a last-layer method on Encoder A cannot. Comparing the two tests the practical cost of freezing the representation, not the isolated quality of the quadratic classifier.

For the three-seed QUAD runs and the three-seed GDumb runs we use mean $\pm$ sample standard deviation; paired improvements are computed within each seed. Numerical convergence is audited separately from predictive accuracy. Incomplete or uncertified Encoder B variational fits are shown only as individual exploratory runs, not as certified three-seed results (Appendix~\ref{app:derivation}).

\begin{table*}[!t]
\centering
\small
\setlength{\tabcolsep}{4pt}
\caption{Encoder A is the original task-0 encoder. Encoder B is trained
jointly on all classes for five epochs using Adam
(learning rate \(10^{-3}\), default settings, zero weight decay,
batch size \(128\)) with seeds \(0,1,2\).
Training uses the stratified \(90\%\) partition of the official
training set, with the remaining \(10\%\) held out for validation
(split seed \(0\)).
The temporary dense VBLL head (KL weight \(1/N\), where \(N\)\ is the encoder-training set size) is discarded
before last-layer fitting.
Both encoders are evaluated on the same validation split.
Joint quadratic VBLL for EMNIST Encoder A was not fitted.
For EMNIST Encoder B, quadratic VBLL seeds 0 and 1 exceed
the prespecified KKT threshold of \(10^{-5}\)
(residuals \(2.08\times10^{-4}\) and approximately
\(2\times10^{-5}\)) and are marked \(\dagger\).
Seed 2 has no saved fit. No three-seed mean is reported.}
\smallskip
\label{tab:encoder-ab}
\begin{tabular}{llcccc}
\hline
Dataset & Head & Seed 0 & Seed 1 & Seed 2 & Mean \\
\hline
\multicolumn{6}{l}{\textit{Encoder A, 10\% validation}} \\
Fashion & Linear VBLL & 0.782333 & 0.769167 & 0.772667 & 0.774722 \\
Fashion & Quadratic MAP & 0.797667 & 0.787500 & 0.787000 & 0.790722 \\
Fashion & Quadratic VBLL & 0.797667 & 0.787500 & 0.786833 & 0.790667 \\
EMNIST & Linear VBLL & 0.667228 & 0.677804 & 0.661538 & 0.668857 \\
EMNIST & Quadratic MAP & 0.709615 & 0.717388 & 0.706090 & 0.711031 \\
EMNIST & Quadratic VBLL & --- & --- & --- & --- \\
\multicolumn{6}{l}{\textit{Encoder B, same 10\% validation}} \\
Fashion & Linear VBLL & 0.888333 & 0.889167 & 0.891667 & 0.889722 \\
Fashion & Quadratic MAP & 0.888333 & 0.888667 & 0.893167 & 0.890056 \\
Fashion & Quadratic VBLL & 0.888333 & 0.888667 & 0.893167 & 0.890056 \\
EMNIST & Linear VBLL & 0.938942 & 0.935497 & 0.938622 & 0.937687 \\
EMNIST & Quadratic MAP & 0.939984 & 0.936138 & 0.938942 & 0.938355 \\
EMNIST & Quadratic VBLL & 0.939984$^{\dagger}$ & 0.936138$^{\dagger}$ & --- & --- \\
\hline
\end{tabular}
\end{table*}

\begin{table*}[!t]
\centering
\small
\setlength{\tabcolsep}{4pt}
\caption{Pixel baselines on the stratified 64/16/20 split of the pooled official train and test images.
Numbers are evaluated on the baseline 20\% test partition, with settings chosen on its 16\% validation partition.
This split differs from the original QUAD validation and official test sets.
GDumb entries are the last task, mean \(\pm\) sample standard deviation over seeds 0--2.}
\smallskip
\label{tab:pixel-gdumb}
\smallskip
\begin{tabular}{lllc}
\hline
Dataset & Method & Setting chosen on validation & 20\% test \\
\hline
Fashion & NCM & L2 & 0.679714 \\
Fashion & PCA + LDA & 256 components & 0.817571 \\
Fashion & PCA + QDA & 64 components, ridge 0.1 & 0.800571 \\
Fashion & Logistic regression & \(C=0.01\) & 0.853857 \\
EMNIST & NCM & L2 & 0.561779 \\
EMNIST & PCA + LDA & 128 components & 0.614663 \\
EMNIST & PCA + QDA & 64 components, ridge 0.1 & 0.839354 \\
EMNIST & Logistic regression & \(C=0.01\) & 0.721223 \\
\hline
Fashion & GDumb & memory 20 & \(0.5577 \pm 0.0167\) \\
Fashion & GDumb & memory 100 & \(0.6306 \pm 0.0042\) \\
Fashion & GDumb & memory 200 & \(0.6925 \pm 0.0149\) \\
Fashion & GDumb & memory 500 & \(0.7489 \pm 0.0108\) \\
Fashion & GDumb & memory 1000 & \(0.7785 \pm 0.0045\) \\
Fashion & GDumb & memory 2000 & \(0.8253 \pm 0.0042\) \\
Fashion & GDumb & memory 5000 & \(0.8526 \pm 0.0034\) \\
EMNIST & GDumb & memory 50 & \(0.2771 \pm 0.0356\) \\
EMNIST & GDumb & memory 100 & \(0.3883 \pm 0.0204\) \\
EMNIST & GDumb & memory 200 & \(0.4822 \pm 0.0148\) \\
EMNIST & GDumb & memory 500 & \(0.6457 \pm 0.0190\) \\
EMNIST & GDumb & memory 1000 & \(0.7278 \pm 0.0226\) \\
EMNIST & GDumb & memory 2000 & \(0.8050 \pm 0.0111\) \\
EMNIST & GDumb & memory 5000 & \(0.8602 \pm 0.0035\) \\
\hline
\end{tabular}
\end{table*}

\subsection{The gain from a quadratic head depends on the representation}
On Fashion-MNIST with Encoder A, jointly fitted linear VBLL obtains $77.47\pm0.68\%$ validation accuracy over three seeds. Joint quadratic VBLL obtains $79.07\pm0.61\%$, with a \emph{paired} improvement of $1.59\pm0.21$ percentage points. Joint quadratic MAP obtains $79.07\pm0.60\%$. All three methods use the same fixed encoder, fixed input features for their respective score components, and the same full set of head-training examples. The gain is therefore evidence for the usefulness of the added quadratic decision function in this restricted feature space. The near-equality of MAP and VBLL accuracy is not evidence that the variational objectives or predictive distributions are identical.

With Encoder B the Fashion-MNIST accuracies are much higher: joint linear VBLL reaches $88.97\pm0.17\%$, while quadratic MAP and quadratic VBLL both reach $89.01\pm0.27\%$. The mean paired improvement is only 0.03 percentage points. The extra quadratic parameters bring almost no accuracy improvement in this regime. On EMNIST Encoder B, linear VBLL reaches 93.77\% and quadratic MAP reaches 93.84\% across three seeds (a paired difference of \(0.067\pm0.036\) percentage points). These numbers come from the complete Linear/MAP rows in Table~\ref{tab:encoder-ab}. Quadratic VBLL does not have a certified three-seed result for EMNIST Encoder B.

On Fashion, Encoder A learned from the first two classes and Encoder B from all ten. The measured quadratic gain is much larger with Encoder A. This is \emph{consistent with} a quadratic head compensating for missing class separation in the fixed features, but it does not prove that representation quality alone caused the difference. Training data exposure, optimization of the encoder, and the resulting geometry all change between A and B. Two regimes and two small image datasets are insufficient to establish a universal trend.

\subsection{A stronger representation can matter more than a stronger head}
Simple pixel-based classifiers reach higher absolute accuracy than the original Encoder A pipeline. On Fashion-MNIST, validation-selected logistic regression reaches 85.39\% on the baseline 20\% test partition; Encoder A Adaptive reaches \(76.92\pm0.06\%\) on the separate official dataset test. On EMNIST Letters, PCA+QDA reaches 83.94\% on the baseline holdout, compared with \(69.77\pm0.67\%\) for Adaptive on the official dataset test. These are \emph{not paired comparisons}: the evaluation splits and the features differ. The pixel classifiers learn from all classes, whereas Encoder A was trained using only the first two.

GDumb, which retrains the encoder, shows the same practical limitation of the original pipeline. On the baseline validation split, its Fashion-MNIST accuracy is \(78.29\pm0.24\%\) with 1,000 stored images and \(82.45\pm0.10\%\) with 2,000. Encoder A Adaptive reaches \(78.64\pm0.69\%\) on the different QUAD validation split, using all 54,000 head-training images. On EMNIST, GDumb reaches \(72.38\pm2.07\%\) with 1,000 images on baseline validation, versus \(70.44\pm0.55\%\) for Adaptive on QUAD validation. On the baseline 20\% test partition, GDumb reaches 82.53\% with 2,000 images on Fashion and 72.78\% with 1,000 on EMNIST. The corresponding QUAD official test accuracies are 76.92\% and 69.77\%, but they are measured on \emph{different evaluation partitions}. Taken together, these results show how much the full pipeline can gain when the representation is trainable; they do not measure an isolated effect of the head.

We do not use this experiment to claim that one method is a fair computational or memory-budget equivalent of the other. GDumb trains its network for 50 epochs from scratch on the stored data; Encoder A used five epochs on the first task. The contrast includes both representation adaptation and training-budget differences. We therefore do not claim that the original full-history quadratic pipeline is competitive with methods that retrain the encoder.

\subsection{Sequential quadratic updates help, but do not solve the main limitation}
Within Encoder A, Adaptive and Frozen quadratic VBLL have the same head parameterization, objective, data access, and frozen encoder. The only difference is whether quadratic means of old classes remain trainable. On the independent official test set, Adaptive improves over Frozen by a \emph{paired} $0.42\pm0.10$ percentage points on Fashion and $1.23\pm0.20$ on EMNIST Letters. The final gain is positive for all three seeds of both datasets. On validation, the corresponding paired improvements are $0.39\pm0.10$ and $1.36\pm0.24$ points. In this full-history setting, updating old quadratic coefficients improves accuracy relative to freezing all old coefficients.

Joint quadratic MAP is still more accurate on the official test: 77.36\% versus 76.92\% on Fashion, and 70.63\% versus 69.77\% on EMNIST, using three-seed means. The MAP comparison changes both the set of free parameters and the training objective. Its gap is therefore not a clean estimate of the cost of freezing old linear posteriors. More importantly, with the entire past training set available, retaining historical linear posteriors is a design constraint rather than an identified practical necessity. We cannot claim a memory advantage or a better alternative to joint refitting from these experiments.

\Needspace{14\baselineskip}
\subsection{What can be said about Bayesian uncertainty?}
The variational head has a learned linear variance $s_c$ and a fixed quadratic covariance. In our evaluation its predictions use mean logits, so posterior uncertainty is not used directly at prediction time. On Fashion-MNIST Encoder A, joint quadratic MAP and quadratic VBLL have almost identical validation accuracy (both 79.07\%). On Encoder B they again have the same displayed mean accuracy (89.01\%). These results support the value of the quadratic \emph{score function} under some representations, not a separate empirical advantage of Bayesian uncertainty.

Adaptive training lowers the mean-score NLL relative to Frozen on the official test: 0.651 to 0.637 on Fashion and 1.115 to 1.074 on EMNIST. This comparison also changes the historical quadratic means. It cannot attribute the NLL reduction to variance learning. To establish Bayesian value one would need a separate posterior-predictive or uncertainty-focused experiment with a controlled MAP comparator. We do not make that claim here.

\begin{figure}[t]
\centering
\IfFileExists{gdumb_memory.pdf}{%
  \includegraphics[width=\linewidth,height=42mm,keepaspectratio]{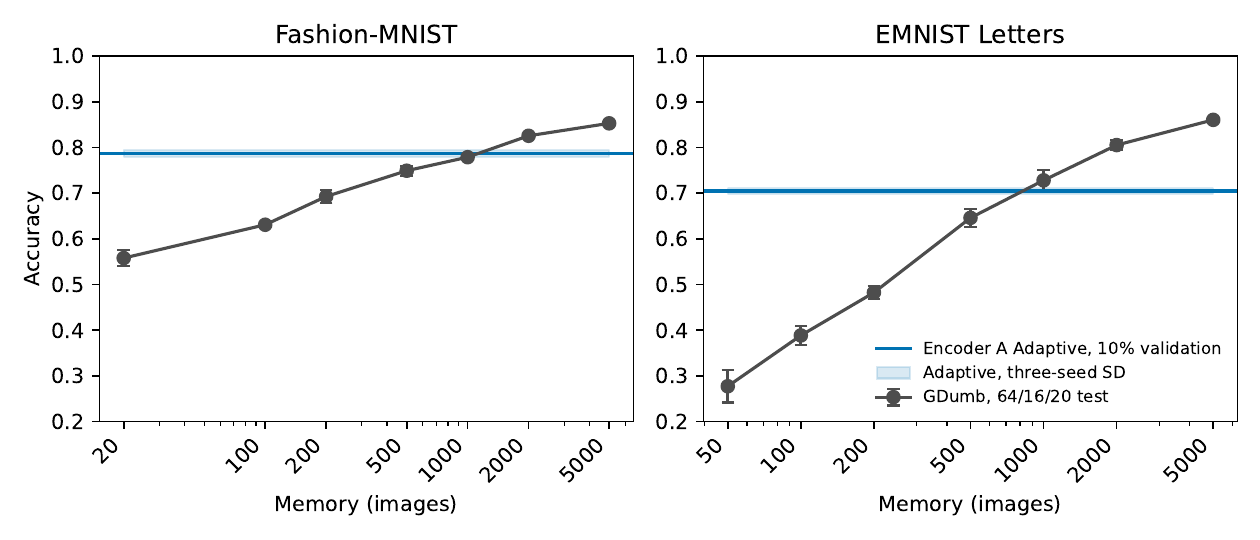}%
}{%
  \fbox{\parbox[c][35mm][c]{\dimexpr\linewidth-2\fboxsep-2\fboxrule\relax}{\centering\footnotesize Figure file missing: \texttt{gdumb\_memory.pdf}}}%
}
\caption{GDumb accuracy against memory on the 20\% test of the 64/16/20 split, last task.
Points are means over seeds 0--2; bars are the sample standard deviation.
The blue line is Encoder A Adaptive on the separate 10\% validation split
(\(0.7864 \pm 0.0069\) Fashion, \(0.7044 \pm 0.0055\) EMNIST); the band is that three-seed standard deviation.
These lines come from different train/validation/test partitions and should not be read as a matched comparison.}
\label{fig:gdumb-memory}
\end{figure}

\begin{table*}[!t]
\centering
\small
\setlength{\tabcolsep}{4pt}
\caption{Paired Adaptive minus Frozen accuracy on the original QUAD protocol.
Validation is the 10\% split. Test is the official dataset test, scored once on the saved heads.
Seeds are 0, 1, 2; entries are accuracy fractions (e.g., 0.004233 = 0.4233 percentage points), with sample standard deviation across seeds.}
\smallskip
\label{tab:paired-gains}
\begin{tabular}{llcccc}
\hline
Dataset & Split & Seed 0 & Seed 1 & Seed 2 & Mean \\
\hline
Fashion & 10\% validation & 0.005000 & 0.003500 & 0.003167 & \(0.003889 \pm 0.000977\) \\
Fashion & Official test & 0.004500 & 0.005100 & 0.003100 & \(0.004233 \pm 0.001026\) \\
EMNIST & 10\% validation & 0.015224 & 0.010897 & 0.014824 & \(0.013648 \pm 0.002391\) \\
EMNIST & Official test & 0.012067 & 0.014375 & 0.010337 & \(0.012260 \pm 0.002026\) \\
\hline
\end{tabular}
\end{table*}

\section{Discussion and Conclusion}
On Fashion-MNIST, the quadratic head improves over a linear VBLL head when the encoder was trained only on the first two classes. When the encoder was trained jointly on all classes, the improvement is negligible. In these experiments, adding a quadratic term did not compensate for the difference between the two representations. This is why the encoder-training protocol matters when evaluating a more expressive classifier.

This study has several limits. We used Fashion-MNIST and EMNIST Letters, LeNet-5 encoders, fixed feature constructions, and a small set of encoder-training regimes. We did not isolate feature quality from all other differences in encoder training, show an accuracy advantage from Bayesian posterior uncertainty, establish efficient operation under a limited replay budget, or compare every method under a matched hyperparameter-search budget. Classifier scales and prior strength can affect performance, but the original QUAD configuration was fixed rather than selected through a new sweep. No conclusion about larger images or modern pretrained representations follows from these results.

In the sequential experiment, updating old quadratic coefficients gave modest, repeatable gains over freezing them. For the joint experiments, the larger change came from how the encoder was trained. This suggests checking the representation before adding complexity to the final layer.

\section{Related Work}
Our variational objective follows VBLL \citep{harrison2024vbll}, which models Gaussian uncertainty in the weights of the final layer. We add discriminatively learned symmetric quadratic terms. We retain a separate quadratic MAP control because better accuracy would not, by itself, establish a benefit from the posterior variance.

Quadratic decision boundaries are not new. Regularized discriminant analysis \citep{friedman1989rda} addresses unstable covariance estimates in LDA and QDA; these are natural classical controls. In class-incremental learning, FeCAM \citep{goswami2023fecam} uses class-specific covariance estimates and Mahalanobis classification on fixed features. Our matrices instead parameterize directly optimized class scores and need not be covariance matrices. The difference lies in how the quadratic coefficients are estimated.

FeTrIL \citep{petit2023fetril} freezes a feature extractor and transfers class information through pseudo-features; RanPAC \citep{mcdonnell2023ranpac} combines pretrained representations with a frozen nonlinear random feature map. Both make the strength and origin of the features central to the method, unlike our initial-task-only encoder. GDumb \citep{prabhu2020gdumb} is a practical counterpoint: training a model afresh from a class-balanced image buffer also updates the representation. We evaluate it to expose the limitation of a fixed early encoder, not to claim a matched comparison of last layers.

\FloatBarrier

\appendix
\section{Objective and Numerical Details}\label{app:derivation}
Let $f_c=w_c^\top\psi(r)+v_c^\top q(r)$ be the random class score. The factors defined in Section 2 give $\mathbb{E}f_c=\eta_c$ and $\operatorname{Var}(f_c)=s_c\|\psi(r)\|_2^2+\|q(r)\|_2^2$. 

By Jensen's inequality, $\mathbb E\log\sum_ce^{f_c}\le\log\sum_c\mathbb E e^{f_c}$, and the Gaussian moment-generating function gives $\mathbb E e^{f_c}=\exp(\eta_c+\operatorname{Var}(f_c)/2)$. Because $\|q(r)\|_2^2/2$ is the same for all classes, it separates from the log-sum-exp. Removing that parameter-independent input term yields Eq.~\eqref{eq:loss}. The Gaussian KL for the quadratic factor is $\|b_c\|_2^2/2=\|B_c\|_F^2/2$.

With fixed $\psi$ and $q$, every class score is affine in the trainable means and each variance contribution in Eq.~\eqref{eq:loss} is affine in $s_c$. The data term is convex. The KL terms are strictly convex in all free coordinates and the variances belong to a closed interval with positive lower bound. Thus each feasible head problem has a unique minimizer; this statement is only about the chosen optimization objective. The stored original fits were accepted against the bound-aware KKT threshold $10^{-5}$, checked in the solver's parameterization. For EMNIST Encoder B, quadratic VBLL seeds 0 and 1 did not meet the prespecified KKT threshold (residuals $2.08\times10^{-4}$ and approximately $2\times10^{-5}$); seed 2 was not saved. We report these as exploratory fits, without a certified three-seed mean.

The same $\operatorname{vech}_{\sqrt2}$ convention is needed for scores and regularization. If $B$ is symmetric, writing a diagonal coordinate as $B_{ii}$ and each off-diagonal coordinate as $\sqrt2B_{ij}$ gives $\|\operatorname{vech}_{\sqrt2}(B)\|_2^2=\|B\|_F^2$, and $\operatorname{vech}_{\sqrt2}(B)^\top\operatorname{vech}_{\sqrt2}(rr^\top)=r^\top Br$. The raw-code scale $r/\sqrt{d}$, the quadratic feature $q(r)=\operatorname{vech}_{\sqrt2}(rr^\top)/d$, and the Fourier scale $\sqrt{2/128}$ must be retained for exact reproduction.

\section{Reporting and Reproducibility Notes}\label{app:protocol}
QUAD comparison was carried out with fixed task order and a common 90/10 stratified partition per dataset. Its validation statistics were recorded for all tasks; the separate official test was evaluated once on retained heads. Mean-score NLL is the NLL of $\operatorname{softmax}(\eta)$ and should not be called a Bayesian posterior-predictive or calibration result. While the original QUAD hyperparameters were not selected on validation, the model was developed through exploratory experiments; validation accuracy is not an untouched confirmation of every research decision. The seed is the unit of replication, not the individual incremental task. The QUAD head-training data are the 90\% partition, and full-history rehearsal means using every available example from previously seen classes exactly once in the task objective.
\paragraph{Code Availability.}
The source code and experimental results are available at
\url{https://github.com/gmum/continual-vbll}.
\end{document}